\documentclass[lettersize,journal]{IEEEtran}
\usepackage{amsmath,amsfonts,amsthm,amssymb}
\usepackage{algorithm}
\usepackage{algorithmic}
\usepackage{booktabs}
\usepackage{cite}
\newtheorem{definition}{Definition}
\newtheorem{proposition}{Proposition}
\usepackage{array}
\usepackage[caption=false,font=normalsize,labelfont=sf,textfont=sf]{subfig}
\usepackage{textcomp}
\usepackage{stfloats}
\usepackage{url}
\usepackage{verbatim}
\usepackage{graphicx}
\usepackage{xcolor}
\usepackage[most]{tcolorbox}

\definecolor{propblue}{HTML}{F0F5F9}

\tcolorboxenvironment{proposition}{
    enhanced,
    breakable,
    colback=propblue,
    frame hidden,
    boxrule=0pt,
    arc=0pt,
    outer arc=0pt,
    left=5pt,
    right=5pt,
    top=4pt,
    bottom=4pt,
    before skip=6pt,
    after skip=6pt
}

\newtheorem{restatedpropositioninner}{Proposition}
\newenvironment{restatedproposition}[1]
  {\renewcommand{\therestatedpropositioninner}{\ref{#1}}%
   \begin{restatedpropositioninner}}
  {\end{restatedpropositioninner}}

\definecolor{ieeeblue}{rgb}{0.21,0.49,0.74}
\usepackage[pagebackref,breaklinks,colorlinks,allcolors=ieeeblue]{hyperref}

\def\BibTeX{{\rm B\kern-.05em{\sc i\kern-.025em b}\kern-.08em
    T\kern-.1667em\lower.7ex\hbox{E}\kern-.125emX}}
\usepackage{balance}
\begin{document}
\title{Are Hypergraph Benchmarks Truly Higher Order? \ An Information Theoretic Evaluation}

\author{
Yanming Xia and Angelica Aviles-Rivero$^*$%
\thanks{Yanming Xia is with Qiuzhen College,
Tsinghua University, Beijing, China
(e-mail: xiaym23@mails.tsinghua.edu.cn).}
\thanks{Angelica Aviles-Rivero is with the
Yau Mathematical Sciences Center, Tsinghua University,
Beijing, China
(e-mail: aviles-rivero@tsinghua.edu.cn).}
\thanks{$*$Corresponding author: Angelica Aviles-Rivero.}
}

\markboth{}%
{How to Use the IEEEtran \LaTeX \ Templates}

\maketitle

\begin{abstract}
Do existing hypergraph benchmarks truly require higher order information? Surprisingly, we find that many do not.
We introduce an information theoretic framework for quantifying the
task relevant information lost when a hypergraph is reduced to its clique
expansion.
Within this framework, we introduce the \emph{mutual information gap},
$\Delta I = I(HG;Y)-I(G;Y)$,
which quantifies the task relevant information lost under clique expansion.
We prove that $\Delta I$ is exactly equal to the gap in Bayes optimal
cross entropy, thereby characterizing the irreducible loss in optimal
predictive performance incurred by clique expansion.
Using complementary generative and neural mutual information estimators,
we show that synthetic benchmarks exhibit substantial mutual information
gaps, whereas several widely used real world hypergraph benchmarks retain
nearly all task relevant information in their clique expanded graph
representations.
These findings suggest that many existing benchmarks contain little
task relevant information beyond pairwise graph structure.
More broadly, our framework provides a principled criterion for
distinguishing the intrinsic higher order information content of a
benchmark from the performance of a particular learning model,
establishing a rigorous foundation for future higher order benchmark
design.
\end{abstract}


\section{Introduction}

\begin{table*}[!t]
\centering
\caption{Classification accuracy (Acc) and cross entropy loss (CE) for original hypergraph datasets and clique expanded graph datasets. Accuracy of majority guess and cross entropy loss based on prior distribution of training data is also compared. RHGs are synthetic datasets and others are real world datasets. For each dataset, we scanned a subset of models and hyperparameters in \cite{dhgbenchpaper} and report the test result with lowest validation CE. On synthetic datasets (excluding RHG\_3) clique expansion induces substantial performance degradation, whereas RHG\_3 and real world datasets exhibit only modest or negligible differences between hypergraph and graph input.}
\label{tab:dhgbench-classification}
\begin{tabular}{lrrrrrrr}
\toprule
Dataset & \# of class & $HG$ Acc & $G$ Acc & Majority Acc & $HG$ CE & $G$ CE & Prior CE \\
\midrule
RHG\_3 & 3 & $1.00\pm0.00$ & $1.00\pm0.00$ & $0.36\pm0.02$ & $0.01\pm0.01$ & $0.00\pm0.00$ & $1.58\pm0.00$ \\
RHG\_table & 2 & $1.00\pm0.00$ & $0.49\pm0.04$ & $0.53\pm0.03$ & $0.00\pm0.00$ & $1.00\pm0.01$ & $1.00\pm0.01$ \\
RHG\_pyramid & 2 & $0.96\pm0.02$ & $0.50\pm0.03$ & $0.52\pm0.01$ & $0.09\pm0.01$ & $1.00\pm0.00$ & $1.00\pm0.00$ \\
IMDB & 3 & $0.65\pm0.01$ & $0.63\pm0.01$ & $0.43\pm0.00$ & $1.13\pm0.04$ & $1.21\pm0.05$ & $1.52\pm0.01$ \\
Steam & 2 & $0.53\pm0.01$ & $0.53\pm0.03$ & $0.52\pm0.02$ & $0.99\pm0.01$ & $1.01\pm0.01$ & $1.00\pm0.00$ \\
Twitter & 2 & $0.59\pm0.02$ & $0.60\pm0.02$ & $0.60\pm0.02$ & $0.97\pm0.02$ & $0.96\pm0.02$ & $0.97\pm0.01$ \\
\bottomrule
\end{tabular}
\end{table*}

Many real world relational systems involve interactions among more than two entities, such as co-authorship groups, social communities, co-purchase behaviors, and game-tag associations. Hypergraphs provide a natural representation for such data \cite{tuan2020structural}. 

Unlike ordinary graphs, hypergraphs explicitly preserve higher-order interactions that cannot, in general, be represented by pairwise edges alone.
Consequently, they may retain relational information that is lost when higher-order interactions are reduced to pairwise connections. This richer representation has motivated the development of numerous hypergraph learning methods designed to exploit higher-order structure for downstream prediction tasks.

A growing number of hypergraph neural networks (HGNNs, \cite{sheafhnnpaper,hypergcnpaper,zhou2006learning,feng2024hypergraph,chien2022you,wangequivariant}) have been proposed to model these higher order interactions. Superior performance on standard hypergraph benchmarks (\textit{e.g.} \cite{dhgbenchpaper}) is often presented as evidence that the proposed model can exploit higher order structure. However, a benchmark can reveal higher order learning ability only when higher order information is relevant to its prediction task. If the label can already be determined from pairwise relations, then a model's superior performance should be attributed to its greater capacity, more efficient message passing or smoother optimization landscape, rather than its higher order structure sensitivity. This concern is reflected in Table \ref{tab:dhgbench-classification}. On deliberately constructed higher order tasks, replacing the hypergraph with its clique expansion causes substantial degradation in classification performance. In contrast, on several real world benchmarks, models operating on clique expanded graphs perform similarly to those using the original hypergraphs. These observations raise a fundamental question: do existing hypergraph benchmarks genuinely evaluate a model's ability to exploit higher order information?

\begin{figure}[!t]
\centering
\includegraphics[width=1.0\linewidth]{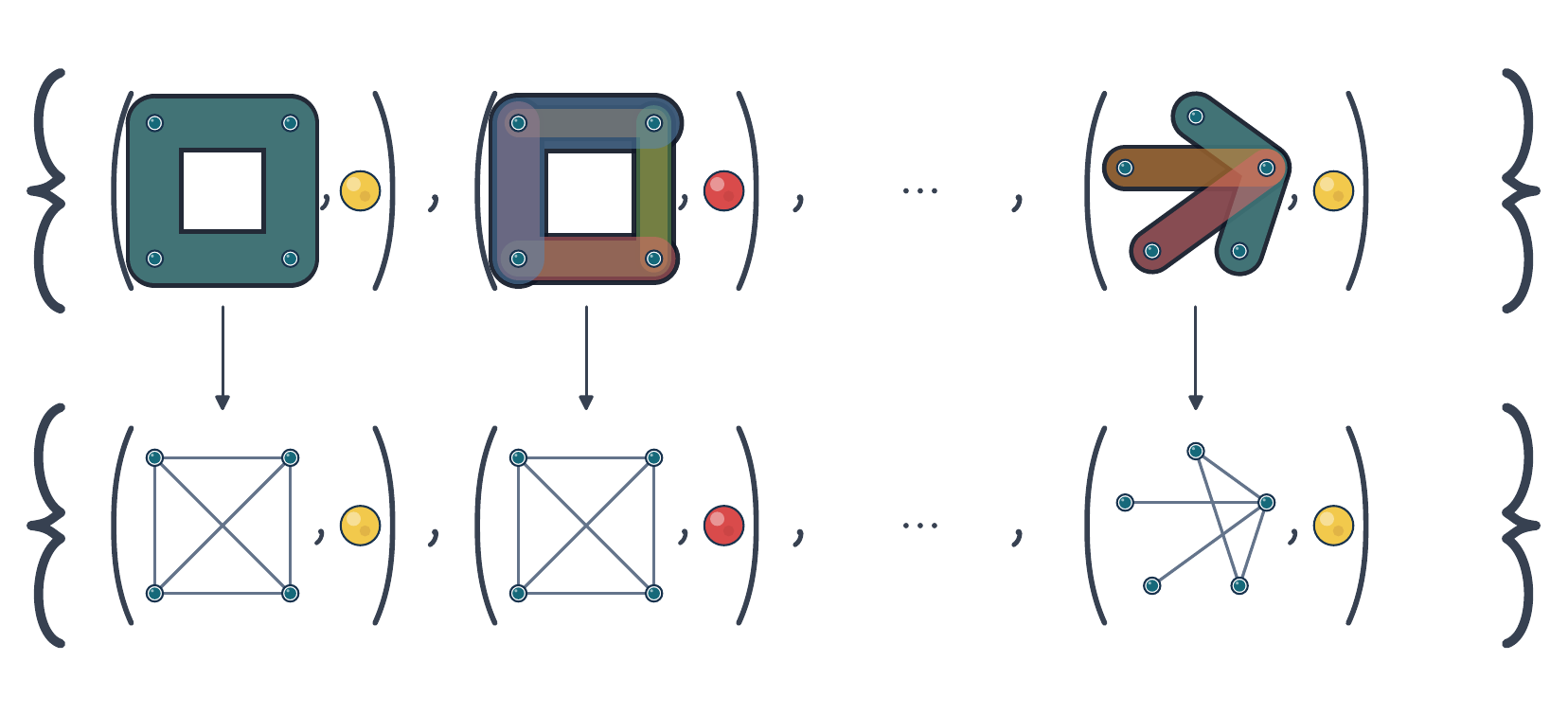}
\caption{Clique expansion. The upper row is a hypergraph dataset and the lower row is its corresponding graph dataset. For each sample, the hypergraph is clique expanded into a graph and the label is unchanged. Clique expansion is in general lossy and the graph dataset may contain samples with same graph but different labels.}
\label{fig:clique-visualize}
\end{figure}

This question also has practical implications. Constructing faithful hypergraphs often requires collecting and retaining group level incidence information, which introduces additional costs in data acquisition, storage, preprocessing, and modeling. If the higher order structure contributes little task relevant information, ordinary graph neural networks \cite{gcnpaper,gatpaper,graphsagepaper,ginpaper,gilmer2017neural} may be sufficient and considerably easier to deploy. 

Mutual information \cite{shannon1948mathematical,info-theory-book}
provides a natural measure of the task relevant information contained in a
data representation. Inspired on this principle, we propose a novel
information theoretic framework for evaluating hypergraph benchmarks.
Within this framework, clique expansion (Figure~\ref{fig:clique-visualize}, \cite{graph-theory-book})
serves as the canonical pairwise representation, and we introduce the
\emph{mutual information gap}, which quantifies the task-relevant
information lost under clique expansion. This gap characterizes whether a
benchmark can meaningfully evaluate a model's higher-order learning
ability. Our contributions are: 

\noindent $\bullet$ We formulate the first information theoretic theory of hypergraph benchmark informativeness. Specifically, we characterize when a hypergraph benchmark is intrinsically incapable of distinguishing higher order learning from pairwise graph learning, independent of the learning architecture.

\noindent $\bullet$ We introduce the \textit{mutual information gap} $\Delta I=I(HG;Y)-I(G;Y)$, a model independent functional that quantifies the task relevant information destroyed by clique expansion and serves as a necessary criterion for benchmark informativeness.
    
\noindent $\bullet$ We establish an exact information theoretic characterization by proving that the mutual information gap is identical to the Bayes optimal cross entropy gap. This result identifies $\Delta I$ as the irreducible predictive benefit of preserving higher order structure and yields a fundamental upper bound on the achievable advantage of higher order models.

\noindent $\bullet$ We derive practical estimators for the mutual information gap and validate the proposed theory on synthetic and real world benchmarks, demonstrating that many widely used hypergraph datasets contain negligible higher order information despite their non-pairwise topology.
{
\section{Related Works}
Most modern graph neural networks (GNNs) can be described under the message passing framework, where node representations are iteratively updated by aggregating information from pairwise neighbors \cite{gilmer2017neural}. Representative architectures include GCN, which employs normalized graph convolution \cite{gcnpaper}; GraphSAGE, which learns inductive neighborhood aggregation functions \cite{graphsagepaper}; GAT, which assigns attention weights to neighboring nodes \cite{gatpaper}; and GIN, which uses injective multiset aggregation and achieves expressive power comparable to the one dimensional Weisfeiler–Lehman test \cite{ginpaper}. Despite their architectural differences, these methods operate on pairwise graph relations.

Hypergraph neural networks extend message passing to interactions involving arbitrary numbers of vertices. Early spectral hypergraph learning generalized graph Laplacians to hypergraphs \cite{zhou2006learning}, forming the basis of HGNN \cite{hgnnpaper}. HyperGCN approximates each hyperedge using a sparse set of pairwise edges before applying a GCN \cite{hypergcnpaper}. \cite{unignnpaper}interprets hypergraph propagation as two stage vertex-to-hyperedge and hyperedge-to-vertex aggregation, allowing standard GNN operators to be generalized to hypergraphs. AllSet formulates these two stages as learnable multiset functions \cite{chien2022you}, while EDHNN models general equivariant hypergraph diffusion operators \cite{wangequivariant}. Sheaf Hypergraph Networks further introduce learnable transformations between vertices and hyperedges to model heterogeneous relations \cite{sheafhnnpaper}.

Information theory provides a principled framework for quantifying statistical dependence and representation loss. Entropy and mutual information were introduced by Shannon \cite{shannon1948mathematical} and systematically introduced in \cite{info-theory-book}. Information theoretic objectives have been widely applied in machine learning. The information bottleneck seeks representations that compress the input while retaining information relevant to the target \cite{tishby2000information}, and the variational information bottleneck makes this objective applicable to neural networks \cite{alemi2017deep}. MINE estimates mutual information through a neural lower bound based on the Donsker–Varadhan representation \cite{belghazi2018mutual}. Mutual information maximization has also been used for self-supervised representation learning in Contrastive Predictive Coding \cite{oord2018representation}, Deep Graph Infomax \cite{velickovic2018deep}, and InfoGraph \cite{Sun2020InfoGraph}. 

While standard benchmarks have played a central role in evaluating graph and hypergraph models \cite{morris2020tudataset,hu2020open,dwivedi2023benchmarking,dwivedi2022long,dhgbenchpaper}, existing evaluations—including comparisons against graph reductions such as clique or line expansions \cite{agarwal2006higher,yang2022semi}—remain largely model-centric, inferring higher-order utility from the downstream performance of specific architectures. Conversely, prior information-theoretic methods on graphs primarily employ mutual information as a training objective to learn node or graph embeddings, rather than to characterize datasets. Our work addresses this gap by repurposing mutual information as an intrinsic, model-independent diagnostic of hypergraph benchmark informativeness. Specifically, through the mutual information gap $\Delta I = I(HG;Y) - I(G;Y)$ and its exact equivalence to the Bayes-optimal cross-entropy gap, we disentangle the task-relevant higher-order information inherent in a dataset from model capacity and optimization confounders.
}

\section{Methods}
This section formalizes higher order information in the context of clique expansion. Throughout the paper, a hypergraph is denoted by
$hg=(V,E)\in HG$, where
$V=\{v_1,\ldots,v_n\}$ is the vertex set and
$E=\{e_1,\ldots,e_m\}$ is the hyperedge set, with each hyperedge
$e_j\subseteq V$ containing an arbitrary number of vertices. $HG$ is the set of all possible hypergraphs. We first define when a model is capable of exploiting information beyond the pairwise structure and when a dataset cannot reveal this capability. Next, we show that a dataset's ability to evaluate higher order learning is characterized by its mutual information gap
$\Delta I = I(HG;Y)-I(G;Y)$.
Finally, we connect this information gap to classification performance through Bayes optimal cross entropy and accuracy.
\subsection{Mutual Information Preliminaries}
Mutual information measures how much information one random variable contains about another. 
For an input representation $X$ and label $Y$, it is defined as
$$
I(X;Y)
=
D_{\mathrm{KL}}\big(p(x,y)\,\|\,p(x)p(y)\big),
$$
or equivalently,
$$
I(X;Y)=H(Y)-H(Y\mid X),
$$
where $H(Y)$ is the entropy of $Y$ and $H(Y\mid X)$ is conditional entropy of $Y$ given $X$. Thus, $I(X;Y)$ quantifies how much observing $X$ reduces the uncertainty of the label. 
In our setting, $X$ can be either the original hypergraph $HG$ or its clique-expanded graph $G=C(HG)$. 
Since the entropy of label distribution $H(Y)$ is fixed for the same dataset, a larger $I(X;Y)$ corresponds to a smaller conditional entropy $H(Y\mid X)$, and therefore to a lower Bayes optimal cross entropy. 

Therefore, the key question is not how much structural information is lost under clique expansion, but how much \emph{label relevant} information is lost. Mutual information provides exactly this characterization.

\subsection{Problem Formulation}

We study inductive, topology-only hypergraph classification task with a finite label set
\(Y=\{1,\ldots,K\}\). A hypergraph classification dataset is a finite sample set from the joint distribution \(P_{(hg,y)}\).

For a hypergraph \(hg=(V,E_{hg})\), we use the unweighted clique expansion
\[
\begin{aligned}
C(hg)&=(V,E_{C(hg)}),\\
E_{C(hg)}:&=\big\{\{u,v\}:u\neq v,\ \exists e\in E_{hg}\text{ s.t. }\{u,v\}\subseteq e\big\}.
\end{aligned}
\]
Thus, repeated co-occurrences and hyperedge sizes are not retained. This converts a hypergraph dataset to a graph dataset by doing clique expansion to all hypergraph samples and the induced graph distribution is the pushforward
\[
\begin{aligned}
\{(hg_i,y_i)\}&\to\{(C(hg_i),y_i)\}\\
P_{(g,y)}:&=(C\times \operatorname{id}_{Y})_{\#}P_{(hg,y)}.
\end{aligned}
\]
Throughout this paper, `pairwise relation' means information preserved by this particular map \(C\), whereas `higher order relation' means information that distinguishes hypergraphs lying in the same fiber
\[C^{-1}(g)=\{hg\mid C(hg)=g\}.\] 
This notion is therefore relative to the chosen expansion: a weighted or motif augmented expansion would generally induce a different information gap.  We focus on clique expansion for its simplicity and widespread use.

Below we use $HG$ to denote hypergraph random variable and $Y$ the label random variable. $G$ always refers to the corresponding graph random variable obtained by clique expansion. For a hypergraph(graph) dataset, $HG(G)$ is input and $Y$ is output. `Gap' refers to difference between an entity defined for $HG$ and the same entity defined for $G$. 

\begin{definition}[Higher-order-sensitive predictor]
\label{def:higher-order-sensitive}
Let \(\Delta\) denote a model's output space. For a softmax-based classifier, $\Delta$ is the probability simplex. 
A probabilistic hypergraph classifier
\(f:HG\to\Delta\) is \emph{graph equivalent} on \(P_{hg}\) if there exists
\(\tilde f:G\to\Delta\) such that
\[
f=\tilde{f}\circ C.
\]
Otherwise, \(f\) is higher order sensitive. For a discrete distribution, this is equivalent to the existence of two hypergraphs \(hg_1,hg_2\) such that
\[
C(hg_1)=C(hg_2)\quad\text{but}\quad f(hg_1)\neq f(hg_2).
\]
\end{definition}

Definition \ref{def:higher-order-sensitive} characterizes models' capability to utilize higher order relations. In practice, we need datasets to benchmark such capabilities. We therefore introduce a dataset-level condition.

\begin{definition}[Label sufficiency of clique expansion]
\label{def:label-sufficiency}
Clique expansion is \emph{label sufficient} for \(P_{hg,y}\) if
\[
P(y=y_0\mid HG)=P(y=y_0\mid G),\quad\forall y_0\in Y.
\]
Equivalently, \(Y\perp HG\mid G\). For a discrete distribution, this means that the posterior label distribution is constant within every clique expansion fiber: whenever \(C(hg_1)=C(hg_2)\),
\[
P(y=\cdot\mid hg=hg_1)=P(y=\cdot\mid hg=hg_2).
\]
\end{definition}

Definition \ref{def:label-sufficiency} formalizes the statement that the label depends only on pairwise information. The following proposition characterize when a dataset fail to benchmark models' higher order learning ability. 
\begin{proposition}
\label{prop:label-sufficiency}
Assume clique expansion is label sufficient for \(P_{(hg,y)}\). Let \(\ell:Y\times\Delta\to\mathbb{R}\) be a loss function convex in its second argument. For every hypergraph predictor \(f:HG\to\Delta\), there exists a graph predictor \(\tilde{f}:G\to\Delta\) such that
\[
\mathbb{E}_{P_{(hg,y)}}\big[\ell(y,\tilde{f}(C(hg)))\big]
\leq
\mathbb{E}_{P_{(hg,y)}}\big[\ell(y,f(hg))\big].
\]
\end{proposition}
\begin{proof}
Let $P_{(g,y)}$ denote the pushforward measure on $G\times Y$ induced by $P_{(hg,y)}$:
\[
p(g,y)=\sum_{C(hg)=g}p(hg,y).
\]
Since clique expansion is label sufficient, we have $HG\perp Y\mid G$, and hence $p(hg\mid g,y)=p(hg\mid g)$ for events with positive probability. For an arbitrary hypergraph predictor $f:HG\to\Delta$, its expected loss satisfies the following, where the sums over $g$ are restricted to $p(g)>0$:
\[
\begin{aligned}
&\sum_{hg}\sum_y p(hg,y)\ell(y,f(hg))\\
=&\sum_g\sum_y\sum_{hg:C(hg)=g}p(hg,y)\ell(y,f(hg))\\
=&\sum_g\sum_y p(g,y)\mathbb{E}[\ell(y,f(HG))\mid G=g]\\
\geq&\sum_g\sum_y p(g,y)\ell(y,\mathbb{E}[f(HG)\mid G=g]).
\end{aligned}
\]
The last step follows from Jensen's inequality.

For each $g$ with $p(g)>0$, define the graph predictor
\[
\tilde{f}(g)=\mathbb{E}[f(HG)\mid G=g],
\]
and assign an arbitrary prediction in $\Delta$ otherwise. Since $\Delta$ is the probability simplex, $\tilde{f}(g)\in\Delta$. Thus,
\begin{align*}
\sum_g\sum_y&p(g,y)\ell(y,\tilde{f}(g))\\
&\leq\sum_{hg}\sum_y p(hg,y)\ell(y,f(hg)).
\end{align*}
Equivalently,
\[
\mathbb{E}_{P_{(hg,y)}}[\ell(y,\tilde{f}(C(hg)))]
\leq
\mathbb{E}_{P_{(hg,y)}}[\ell(y,f(hg))].
\]
\end{proof}

If a dataset only depend on pairwise relation, then a GNN model $\tilde{f}$ that is agnostic of hypergraph structure can outperform any HGNN model. This dataset could not detect HGNN models' higher order sensitivity. The following proposition connect clique expansion sufficiency with mutual information. 

\begin{proposition}
\label{prop:mi-preservation}
Assume clique expansion is label sufficient for \(P_{(hg,y)}\). Let $I(HG;Y),I(G;Y)$ denote mutual information of distribution $P_{(hg,y)},P_{(g,y)}$ respectively. Then we have $I(HG;Y)=I(G;Y)$. 
\end{proposition}
\begin{proof}
Since $G=C(HG)$, we have
\[
I(HG;Y)=I(HG,G;Y)=I(G;Y)+I(HG;Y\mid G).
\]
Thus,
\[
I(HG;Y)=I(G;Y)\quad \Leftrightarrow\quad I(HG;Y\mid G)=0.
\]
Since clique expansion is label sufficient, the label distribution depends on $hg$ only through $C(hg)$:
\[
p(y\mid hg)=p(y\mid C(hg)).
\]
This implies
\[
HG\perp Y\mid G,
\]
and hence
\[
I(HG;Y\mid G)=0.
\]
\end{proof}
The contrapositive of above proposition is that if $I(HG;Y)>I(G;Y)$, then $\exists hg_1,hg_2$ such that $C(hg_1)=C(hg_2)$ but $p(hg_1,y)\neq p(hg_2,y)$. That is the dataset is aware of higher order relation: it contains hypergraphs with same clique expansion but different label distribution. 

Overall, datasets whose clique expansion is label sufficient cannot effectively benchmark models' higher order learning ability. Such label sufficiency of clique expansion is characterized by the task relevant information loss caused by clique expansion
\[
\Delta I := I(HG;Y)-I(G;Y).
\]
The following proposition connects this mutual information difference with classification accuracy and cross entropy loss. 
\begin{proposition}
\label{prop:main-theory}
The following statements hold:
\[
\Delta I = I(HG;Y\mid G)\geq 0,
\]
\begin{align}
\label{eqn:thoery-delta-optimal-ce-delta-mi}
\mathcal{L}_{\mathrm{CE}}^{*}(G)-\mathcal{L}_{\mathrm{CE}}^{*}(HG)=\Delta I,
\end{align}
and
\[
\operatorname{Acc}^{*}(G)\leq \operatorname{Acc}^{*}(HG),
\]
where
\[
\mathcal{L}_{\mathrm{CE}}^{*}(X)
:=\inf_q\mathbb{E}_{X,Y}[-\log q(Y\mid X)]
\]
and \(\operatorname{Acc}^{*}(X)\) denote the Bayes optimal cross entropy and accuracy under input representation \(X\), respectively.
\end{proposition}
\begin{proof}
Let $HG$ denote the original hypergraph and let $G=C(HG)$ denote its clique expansion. We use $Y$ to denote the prediction label, and write $X\in\{HG,G\}$ for a generic input representation. Since $G$ is a deterministic function of $HG$, observing $HG$ always contains at least as much information as observing $G$. By the chain rule of mutual information,
\[
I(HG;Y)=I(HG,G;Y)=I(G;Y)+I(HG;Y\mid G).
\]
Hence,
\[
\Delta I:=I(HG;Y)-I(G;Y)=I(HG;Y\mid G)\geq 0,
\]
where the inequality follows from the non-negativity of conditional mutual information.

For any probabilistic classifier $q(y\mid x)$, the expected cross entropy loss is
\[
\mathcal{L}_{\mathrm{CE}}(q;X)
=
\mathbb{E}_{(x,y)}
\left[-\log q(y\mid x)\right].
\]
All logarithms are taken in base 2, consistently with the mutual information measured in bits. Using the true posterior $p(y\mid x)$, this loss decomposes as
\[
\mathcal{L}_{\mathrm{CE}}(q;X)
=
H(Y\mid X)
+
\mathbb{E}_{x}
\left[
\mathrm{KL}\big(p(\cdot\mid x)\,\|\,q(\cdot\mid x)\big)
\right].
\]
Since KL divergence is non-negative, the Bayes optimal cross entropy is achieved by $q^*(y\mid x)=p(y\mid x)$, and equals
\[
\mathcal{L}_{\mathrm{CE}}^*(X)=H(Y\mid X).
\]
Since
\[
I(X;Y)=H(Y)-H(Y\mid X),
\]
comparing mutual information is equivalent to comparing Bayes optimal cross entropy. In particular, because $H(Y)$ is the same for hypergraph and graph representations,
\[
\begin{aligned}
\Delta I
&=H(Y\mid G)-H(Y\mid HG)\\
&=\mathcal{L}_{\mathrm{CE}}^*(G)-\mathcal{L}_{\mathrm{CE}}^*(HG).
\end{aligned}
\]

The same posterior also determines Bayes optimal accuracy. The Bayes classifier is
\[
\hat y^*(x)\in\arg\max_y p(y\mid x),
\]
with optimal accuracy
\[
\begin{aligned}
\operatorname{Acc}^*(X)
&=\mathbb{E}_{(x,y)}\left[\mathbf{1}[y=\hat y^*(x)]\right]\\
&=\mathbb{E}_{x}\left[\max_y p(y\mid x)\right].
\end{aligned}
\]
Since $G=C(HG)$ is a deterministic coarsening of $HG$, the posterior $p(y\mid G)$ is an average of $p(y\mid HG)$ over hypergraphs that share the same clique expansion:
\[
p(y\mid G)=\mathbb{E}[p(y\mid HG)\mid G].
\]
The maximum is convex, so conditional Jensen's inequality gives
\[
\max_y\mathbb{E}[p(y\mid HG)\mid G]
\leq
\mathbb{E}[\max_y p(y\mid HG)\mid G].
\]
Taking the outer expectation gives
\[
\operatorname{Acc}^*(G)\leq\operatorname{Acc}^*(HG).
\]
\end{proof}
The quantity \(\Delta I\) measures the information discarded by clique expansion that is relevant to predicting \(Y\), rather than all structural information lost from \(HG\). If \(\Delta I=0\), then \(Y\) is conditionally independent of \(HG\) given \(G\), meaning that the clique expanded graph is sufficient for the task. A large \(\Delta I\), in contrast, indicates an irreducible predictive advantage of the original hypergraph representation. 

We note that empirical accuracy and cross entropy also depend on model capacity, optimization, and finite sample effects. Thus, observed classification performance differences reflect both the information available in a representation and the ability of a particular model to exploit it.

A model may be capable of exploiting higher order structure even when a dataset cannot reveal this capability. We quantify a dataset's ability to evaluate higher order learning using the mutual information gap
$\Delta I = I(HG;Y)-I(G;Y)$:
if $\Delta I=0$, then the dataset cannot benchmark higher order learning ability; if $\Delta I>0$, the dataset can test whether a model exploits higher order structure since clique expansion lose label relevant information.

\subsection{Model Induced Priors}

\begin{figure}[!t]
\centering
\includegraphics[width=1.0\linewidth]{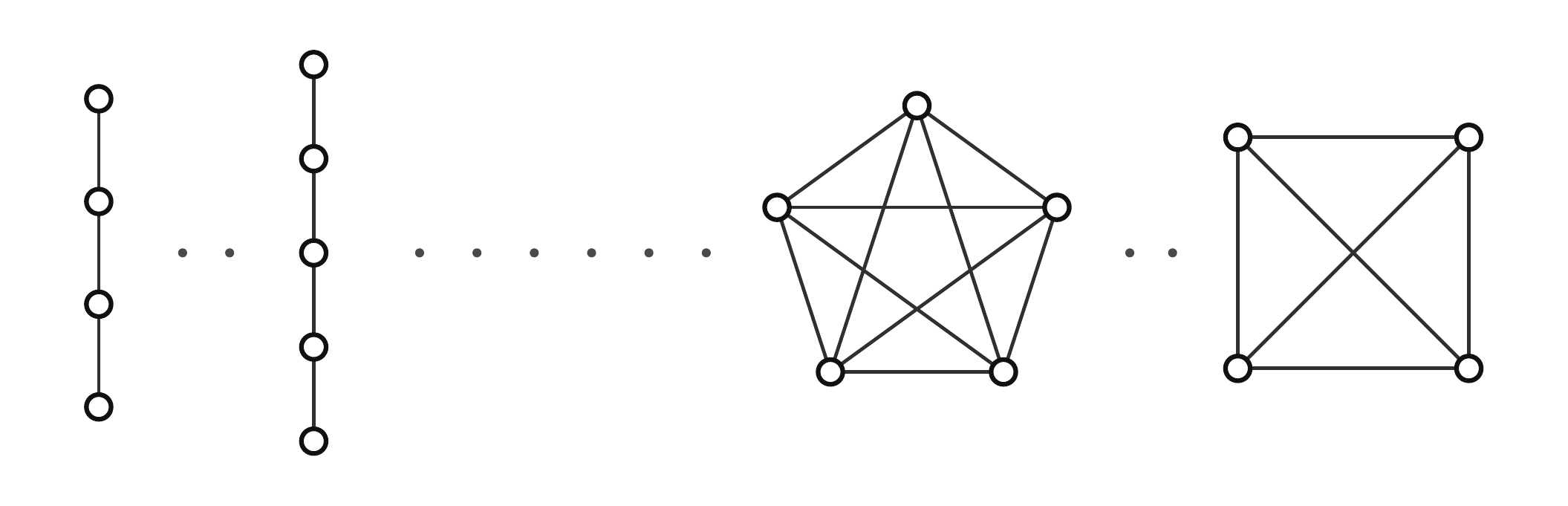}
\caption{Example of distinct but structurally related graphs. All graphs are non-isomorphic. Graphs on the left and graphs on the right are structurally similar respectively, but two groups are structurally different.}
\label{fig:distinct-structure-related-graph}
\end{figure}

There is \textit{no} canonical, task independent probability measure over the space of (hyper)graphs that captures a meaningful notion of structural similarity. Treating every distinct structure as an unrelated atom and estimating its probability solely from empirical frequency would prevent statistical sharing between structurally similar samples and is impractical in such sparse, combinatorial spaces. Figure \ref{fig:distinct-structure-related-graph} illustrates structurally similar yet distinct graphs, which should not be treated as entirely unrelated. Consequently, any practical estimator \textit{necessarily} introduce a model induced implicit prior (in a sense analogous to the deep image prior \cite{deep-image-prior,deep-spectral-prior}). The chosen architecture and learning objective determine which structures are regarded as similar and restrict the admissible (hyper)graph distributions to a particular hypothesis class. The resulting probability and mutual information estimates are therefore necessarily model dependent and biased. Such bias is unavoidable whenever one seeks to model a generalizable distribution over (hyper)graphs beyond treating each distinct structure as an independent point mass. We employed two different estimators, introduced below, with different inductive biases and the alignment of their conclusion reflects properties of datasets.

\paragraph{Generative}
Our first estimator uses a label conditioned autoregressive generative model adapted from the Graph Generative Pre-trained Transformer (G2PT, \cite{g2ptpaper}), where graphs are converted to sequences and a transformer is trained to generate such sequences. For \(X\in\{HG,G\}\), the model approximates the class conditional (hyper)graph distribution \(p(x\mid y)\), allowing mutual information to be estimated as
\[
\begin{aligned}
I(X;Y)&=\mathbb{E}_{P_{(x,y)}}\left[\log \frac{p(x\mid y)}{p(x)}\right]\\
&=\mathbb{E}_{P_{(x,y)}}\left[\log p(x\mid y)-\log\sum_{y'} p(y')p(x\mid y')\right]
\end{aligned}
\]
To adapt G2PT method to hypergraphs, we encode each hyperedge as an auxiliary node and each vertex–hyperedge incidence as a bipartite edge (which is star expansion). Ordinary graphs are processed in the same framework by treating every graph edge as a hyperedge containing exactly two vertices. The exact sequence construction and likelihood calculation are provided in Appendix \ref{appd-g2pt-method}.

\paragraph{Mutual Information Neural Estimation (MINE)}
Mutual Information Neural Estimation (MINE, \cite{minepaper}) estimates the mutual information between representation \(X\in\{HG,G\}\) and label \(Y\) based on the Donsker-Varadhan representation of KL divergence:
\[
\begin{aligned}
I(X;Y)&=D_{\mathrm{KL}}(P_{(x,y)}\|P_xP_y) \\
&\ge
\mathbb{E}_{P_{(x,y)}}[T_\phi(x,y)]-
\log \mathbb{E}_{P_xP_y}[\exp T_\phi(x,y)].
\end{aligned}
\]
where \(T_\phi\) is a learnable scalar valued critic. During training, original (hyper)graph dataset provides matched structure-label pairs as \(P_{(x,y)}\), while mismatched pairs \(P_xP_y\) are obtained by randomly shuffling the labels of the original dataset. A representation containing more label relevant information enables the critic to distinguish these two distributions more effectively and resulting in a larger lower bound.

The critic contains a (H)GNN encoder \(h_\phi(X)\). Consequently, if \(h_\phi(x_1)=h_\phi(x_2),\) then \(T_\phi(x_1,y)=T_\phi(x_2,y), \forall y.\) Thus, the practical estimate \(I_{\mathrm{MINE}}\) reflects the label information accessible through the chosen encoder, \(I(h_\phi(X);Y)\), rather than the full input level mutual information \(I(X;Y)\). It is affected by critic model capacity and therefore underestimate the available information.
Nevertheless, MINE is trained using a joint-versus-product discrimination objective rather than a classification objective and would provides information beyond (H)GNN's classification performance.

{We emphasize that the mutual information gap $\Delta I$ in Proposition~\ref{prop:main-theory} is an exact, model-independent population quantity determined solely by the underlying data distribution $P_{(hg,y)}$. Model dependence arises only in finite-sample estimation, due to the inductive biases of practical mutual information estimators. However, such dependence is unavoidable: characterizing distributions over sparse, combinatorial (hyper)graph spaces from finite samples inevitably reflects the inductive bias of the chosen estimation method. We mitigate this confounding factor by employing two complementary estimators with distinct inductive biases and conducting control and ablation studies that characterize their detection thresholds and stability.}

\section{Results}
We evaluate the proposed framework first on our own synthetic dataset and then on datasets in \cite{dhgbenchpaper}. Across datasets, two mutual information estimators yield consistent conclusions and their estimated information gaps positively correlate with classification degradation. We then present ablation studies on label shuffling, data size and hyperparameters.

\paragraph{A Synthetic Dataset: Hyperedge Counting}

\begin{table}[!t]
\centering
\caption{Illustration of synthetic dataset. The left hypergraph has 4 hyperedges and the right hypergraph has 5 hyperedges. Their clique expansion are the same fully connected graph and contain no information about hyperedge number beyond node number.}
\label{tab:synthetic-data-illustrate}
\begin{tabular}{lcc}
\toprule
Sample & \includegraphics[width=1.5cm]{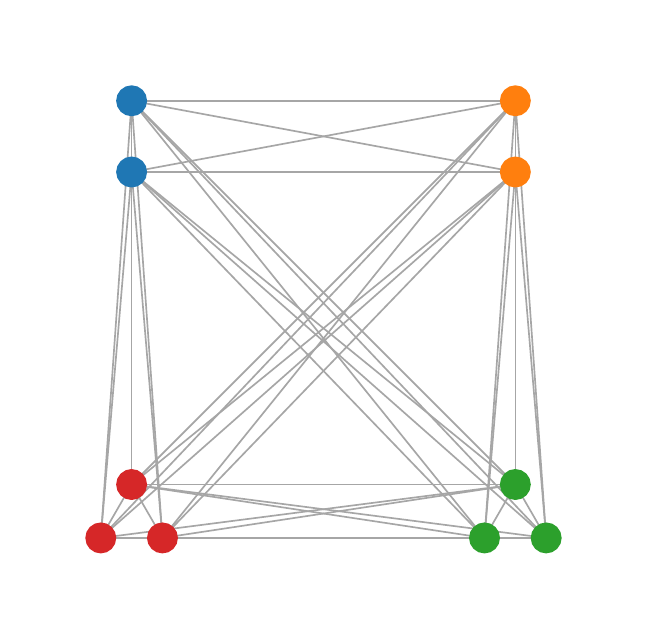}\includegraphics[width=1.5cm]{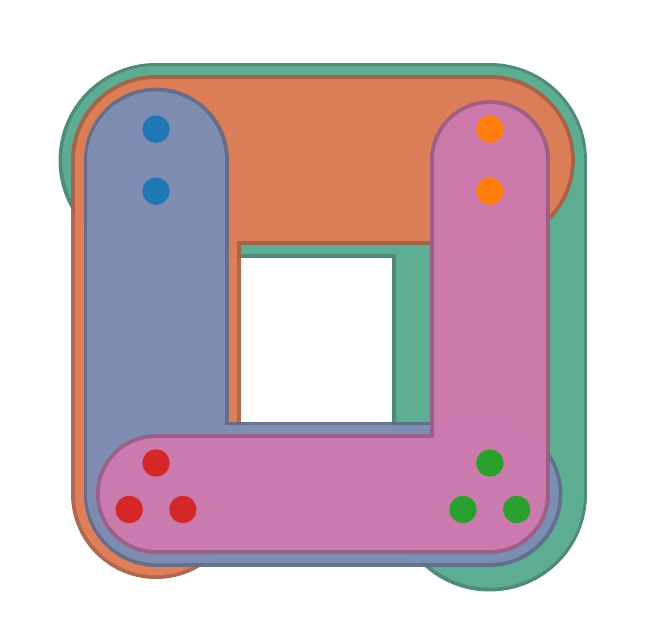} & \includegraphics[width=1.5cm]{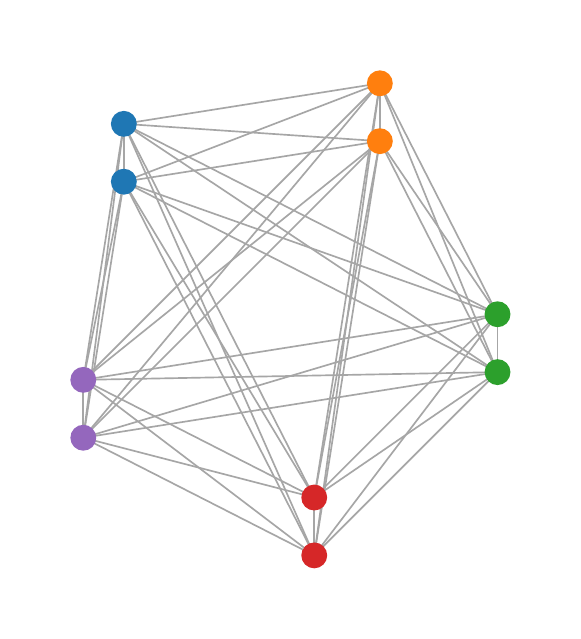}\includegraphics[width=1.5cm]{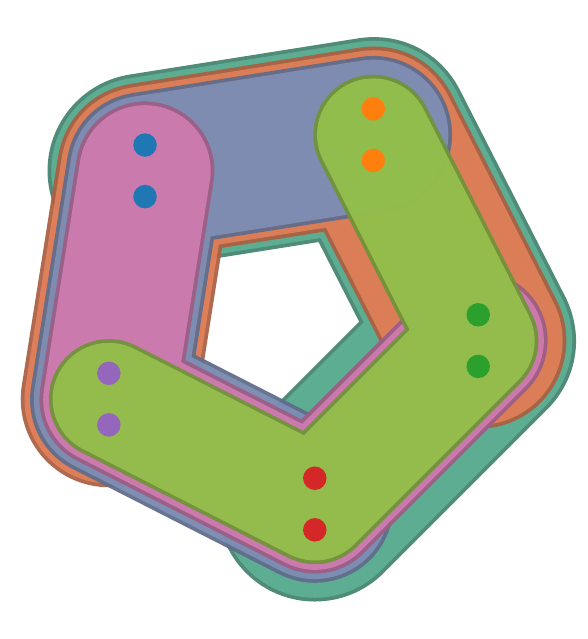} \\
\midrule
Label & 4 & 5 \\
\bottomrule
\end{tabular}
\end{table}

\begin{algorithm}[!t]
\caption{Hyperedge Counting dataset construction}
\label{alg:hyperedge-counting-construction}
\textbf{Parameter}: Node size set: $\mathcal{N}=\{4,\ldots,15\}$\\
\textbf{Output}: Hypergraph dataset $D_{HG}$, graph dataset $D_G$
\begin{algorithmic}[1] 
\STATE $D_{HG}\gets\emptyset,D_{G}\gets\emptyset$
\FOR{$N\in\mathcal{N},a\in\{2,\ldots,N\},r\in\{2,\ldots,a\}$}
\STATE $V \gets \{v_1,\ldots,v_N\}$
\FORALL{integer partitions $(n_1,\ldots,n_a)\vdash N$}
\STATE partition $V$ into $P_1,\ldots,P_a$ with $|P_i|=n_i$
\STATE $E\gets\emptyset$
\FOR{$S \subseteq \{1,\ldots,a\}$ with $|S|=r$}
\STATE $e_S \gets\bigcup_{i\in S}P_i$
\STATE $E \gets E\cup\{e_S\}$
\ENDFOR
\STATE $hg \gets (V,E)$
\STATE $y \gets |E|=\binom{a}{r}$
\STATE $D_{HG}\gets D_{HG}\cup\{(hg,y)\}$
\STATE $D_{G}\gets D_{G}\cup\{(C(hg),y)\}$
\ENDFOR
\ENDFOR
\RETURN $D_{HG},D_G$
\end{algorithmic}
\end{algorithm}

Algorithm \ref{alg:hyperedge-counting-construction} summarizes the construction and Table \ref{tab:synthetic-data-illustrate} illustrate examples of our synthetic dataset. For each node size $N$, we partition the vertex set into $a$ nonempty groups. For every $r\in\{2,\ldots,a\}$, each subset of $r$ groups induces one hyperedge through their union, resulting in $\binom{a}{r}$ hyperedges, which is defined as label of the hypergraph.


\begin{proposition}
\label{prop-synthetic-data}
Under the above construction, for any fixed $N$, all generated hypergraphs have the same clique expanded graph. The mutual information values are \footnotemark
$$
I(HG;Y)=4.4229\ \text{bits}\qquad I(G;Y)=0.0792\ \text{bits}.
$$
\end{proposition}
The proof is provided in Appendix~\ref{appd-proof}.
\footnotetext{These numbers are calculated using a discrete distribution, where the probability of each (hyper)graph is determined by its relative frequency. Nevertheless, this synthetic dataset provides an example in which isomorphic clique-expanded graphs may have different labels, whereas in most existing datasets, the mapping from clique-expanded graphs to labels is injective, making frequency-based probability estimation unsuitable.}
Although clique expansion removes the higher order information, it
preserves the number of vertices \(N\), which is weakly correlated with
the label through the construction parameters. Therefore, \(I(G;Y)\) is
small but nonzero.

\begin{table}[!t]
\centering
\caption{Results for synthetic dataset. Hypergraph inputs enbale more precise classification and all estimators detecting a large loss of label relevant information. Moreover, $I_{\mathrm{G2PT}}$ for hypergraph is close to its theoretical value. }
\label{tab:synthetic-data-result}
\begin{tabular}{lrr}
\toprule
 & $HG$ & $G$ \\
\midrule
Acc.                  & $0.78\pm0.01$  & $0.21\pm0.02$  \\
CE                    & $0.74\pm0.08$  & $4.52\pm0.09$  \\
$I_{\mathrm{G2PT}}$  & $4.60\pm0.15$ &  $0.04\pm0.01$ \\
$I_{\mathrm{MINE}}$   & $3.42\pm0.09$  & $0.02\pm0.00$  \\
$I_{\mathrm{GT}}$     & $4.42$         & $0.08$         \\
\bottomrule
\end{tabular}
\end{table}

Results in Table \ref{tab:synthetic-data-result} shows that hypergraph inputs enable better classification than clique expanded graph inputs. Both G2PT and MINE also estimate markedly more mutual information with label for hypergraphs than for graphs. The G2PT estimates closely match the theoretical values in Proposition \ref{prop-synthetic-data}, whereas the MINE estimates are lower, as expected from its lower bound formulation. 

\paragraph{Other Synthetic Datasets and Real World Datasets}

\begin{table*}[t!]
\centering
\caption{Mutual information for other datasets. Synthetic datasets (excluding RHG\_3) exhibit clear hypergraph–graph information gaps, while the real-world datasets show relatively small or negligible gaps. Moreover, for representations whose classification is near optimal in Table \ref{tab:dhgbench-classification}, the estimated mutual information closely approximate label entropy ($\log_22=1,\log_23=1.58$).}
\label{tab:dhgbench-mi}
\begin{tabular}{lrrrrrrr}
\toprule
Dataset
& $\#$ of label
& $I_{\mathrm{G2PT}}(HG)$
& $I_{\mathrm{G2PT}}(G)$
& $I_{\mathrm{MINE}}(HG)$
& $I_{\mathrm{MINE}}(G)$ \\
\midrule
RHG\_3
& 3
& $1.58\pm0.03$
& $1.32\pm0.46$
& $1.56\pm0.02$
& $1.55\pm0.01$\\
RHG\_table
& 2
& $1.11\pm0.03$
& $0.02\pm0.03$
& $0.98\pm0.01$
& $0.00\pm0.00$\\
RHG\_pyramid
& 2
& $0.92\pm0.02$
& $0.02\pm0.03$
& $0.89\pm0.04$
& $0.00\pm0.00$\\
IMDB
& 3
& $0.13\pm0.03$
& $0.09\pm0.05$
& $0.27\pm0.01$
& $0.29\pm0.03$\\
Steam
& 2
& $0.02\pm0.02$
& $-0.01\pm0.01$
& $0.00\pm0.00$
& $0.00\pm0.00$ \\
Twitter
& 2
& $0.03\pm0.04$
& $-0.06\pm0.03$
& $0.01\pm0.00$
& $0.00\pm0.00$ \\
\bottomrule
\end{tabular}
\end{table*}

\begin{table*}[!t]
\centering
\caption{Classification performance and mutual information differences between original hypergraph inputs and clique expanded graph inputs. Datasets with performance degradation after clique expansion exhibit hypergraph-graph mutual information gap. Least square regression of $\Delta\mathrm{CE}$ on $\Delta I$ yields slopes near 1 as shown in Figure \ref{fig:delta-ce-delta-mi}, consistent with Eq (\ref{eqn:thoery-delta-optimal-ce-delta-mi}). Pearson and Spearman numbers are calculated with mean values. Both accuracy gap and cross entropy gap strongly correlate with our proposed mutual information gap.}
\label{tab:delta-acc-vs-delta-mi}
\begin{tabular}{lrrrrr}
\toprule
Dataset & $\Delta\mathrm{Acc}$ & $\Delta\mathrm{CE}$ & $\Delta I_{\mathrm{G2PT}}$ & $\Delta I_{\mathrm{MINE}}$ \\
\midrule
Hyperedge Counting & $0.57\pm0.02$ & $3.78\pm0.04$ & $4.56\pm0.14$ & $3.40\pm0.09$ \\
RHG\_3 & $0.00\pm0.00$ & $-0.01\pm0.01$ & $0.26\pm0.43$ & $0.01\pm0.01$ \\
RHG\_table & $0.51\pm0.04$ & $1.00\pm0.01$ & $1.08\pm0.00$ & $0.98\pm0.01$ \\
RHG\_pyramid & $0.45\pm0.05$ & $0.91\pm0.02$ & $0.90\pm0.01$ & $0.89\pm0.04$ \\
IMDB & $0.02\pm0.01$ & $0.08\pm0.06$ & $0.04\pm0.04$ & $-0.01\pm0.04$ \\
Steam & $0.01\pm0.03$ & $0.02\pm0.01$ & $0.03\pm0.03$ & $0.00\pm0.00$ \\
Twitter & $-0.01\pm0.02$ & $-0.01\pm0.01$ & $0.08\pm0.07$ & $0.01\pm0.00$ \\
\end{tabular}
\begin{tabular}{lrrrr}
\toprule
 & Pearson w/ $\Delta \mathrm{Acc}$ & Pearson w/ $\Delta \mathrm{CE}$ & Spearman w/ $\Delta \mathrm{Acc}$ & Spearman w/ $\Delta \mathrm{CE}$ \\
\midrule
$\Delta I_{\mathrm{G2PT}}$ & 0.76 & 1.00 & 0.71 & 0.70 \\
$\Delta I_{\mathrm{MINE}}$ & 0.82 & 1.00 & 0.67 & 0.68 \\
\bottomrule
\end{tabular}
\end{table*}

\begin{figure}[!t]
\centering
\includegraphics[width=1.0\linewidth]{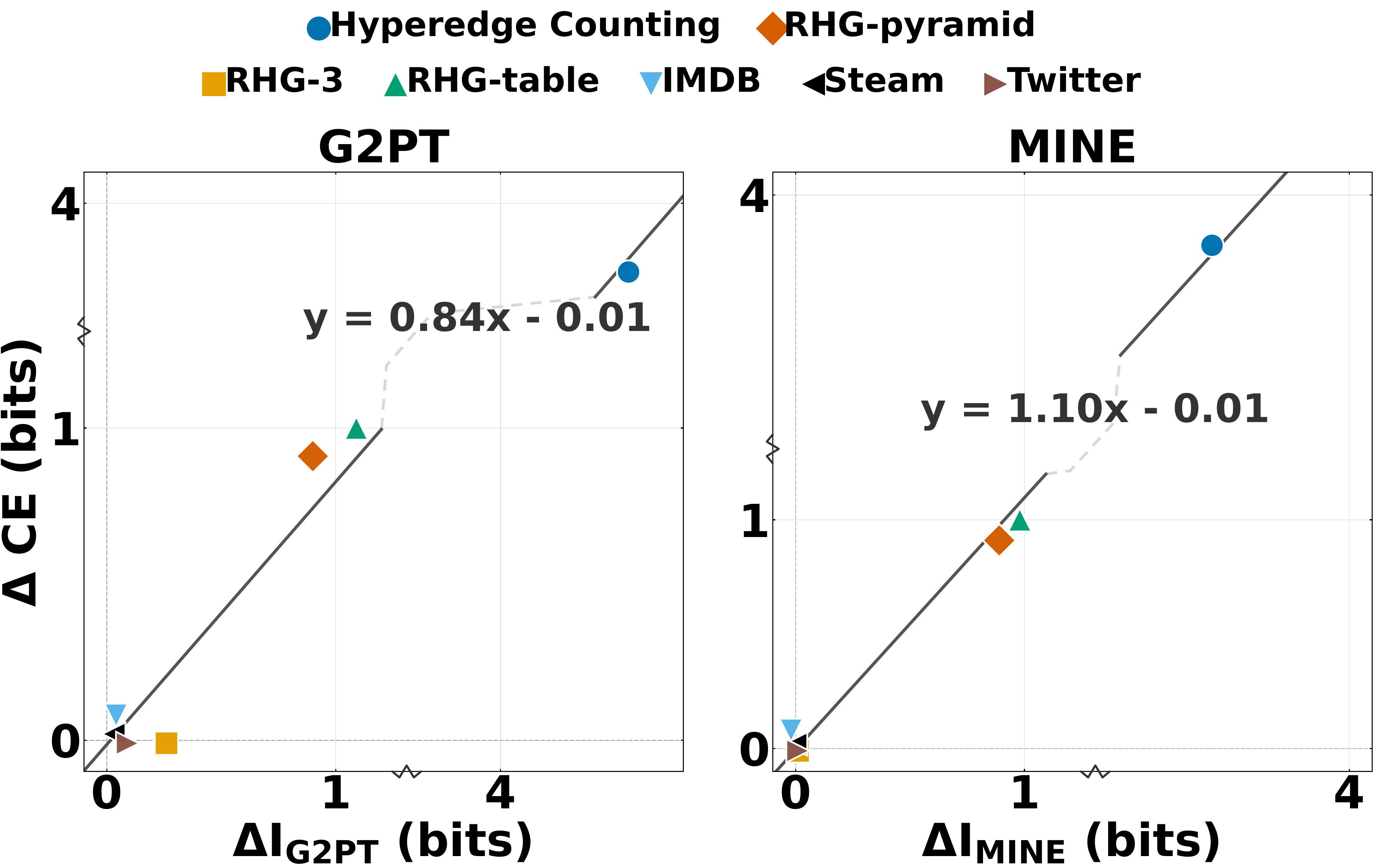}
\caption{Relation between classification cross entropy gap and mutual information gap. Each point represent a dataset. Larger classification cross entropy loss gap comes with larger  mutual information gap. The linear regression yields a slope near $1$ and interception near $0$ for both estimator, as predicted by Eq (\ref{eqn:thoery-delta-optimal-ce-delta-mi}).}
\label{fig:delta-ce-delta-mi}
\end{figure}

\begin{table}[!t]
\centering
\caption{$95\%$ confidence interval bootstrap for $\Delta I_{\mathrm{MINE}}$. For selected datasets, $1000$ replicate of paired hypergraph and graph datasets are constructed. Each replicate contain same number of samples as the original dataset with each sample independently chosen from the original dataset. Hypergraph replicates are first constructed and graph replicates are constructed by clique expanding hypergraph replicates. $95\%$ confidence interval ([CI]) report the $[2.5\%,97.5\%]$ of $\Delta I_{\mathrm{MINE}}$ obtained from these $1000$ bootstraps.}
\label{tab:95-bootstrap}
\begin{tabular}{lrr}
\toprule
Dataset & $\Delta I_{\mathrm{MINE}}$ Mean & $\Delta I_{\mathrm{MINE}}\ 95\%$ [CI]  \\
\midrule
RHG\_3 & $0.00$ & $[-0.02,0.02]$  \\
IMDB & $0.04$ & $[-0.04,0.13]$  \\
Steam & $0.00$ & $[0.00,0.01]$  \\
Twitter & $0.01$ & $[0.00,0.04]$ \\
\bottomrule
\end{tabular}
\end{table}

Table \ref{tab:dhgbench-mi} shows estimated mutual information for several datasets in \cite{dhgbenchpaper}. Small negative estimates are treated as numerical deviations from zero
caused by estimator approximation and finite sample effects. 
For hypergraph and graph of RHG\_3, hypergraph of RHG\_pyramid, hypergraph of RHG\_table, classification is near optimal (Table \ref{tab:dhgbench-classification}) so conditional entropy of label given input $H(Y\mid X)\approx0$. Therefore, the corresponding mutual information satisfy 
\[
\begin{aligned}
I(X;Y)&=H(Y)-H(Y\mid X)\\
&\approx H(Y)\approx\log_2(\#\text{ of label})
\end{aligned}
\]
This is exactly observed: $\log_22=1,\log_23=1.58$. 

As shown in Table \ref{tab:delta-acc-vs-delta-mi}, across datasets and estimation methods, the mutual information gaps strongly correlate with the corresponding classification accuracy and cross entropy gaps with high positive Pearson and Spearman number. In particular, as depicted in Figure \ref{fig:delta-ce-delta-mi}, linear regression of $\Delta\mathrm{CE}$ on $\Delta I$ yields slope close to $1$ and interception close to $0$, exactly as predicted by Eq (\ref{eqn:thoery-delta-optimal-ce-delta-mi}). 

For datasets with small mutual information gap, we further conduct $95\%$ confidence interval bootstrap for $\Delta I_{\mathrm{MINE}}$ as in Table \ref{tab:95-bootstrap}. These results indicate that Hyperedge Counting, RHG\_pyramid, and RHG\_table contain substantial label relevant higher order information and can effectively evaluate a model's ability to exploit higher order structure. The IMDB provide only a modest evaluation of this ability, whereas Steam, Twitter, and RHG\_3 provide no such discrimination because their mutual information gaps are negligible.

\subsection{Ablation Study}
{
\subsubsection{Positive Control}
For a hypergraph dataset, we add a small perturbation to each hypergraph and employ MINE to detect $\Delta I$ of perturbed dataset. Specifically, to a hypergraph label pair $(hg,y)$, add a disconnected component with new vertices $a,b,c,d$ to hypergraph $hg$. Draw $b\sim{\rm Bernoulli}(1/2)$ independently of $(hg,y)$. Use hyperedge $\{a,b,c\},\{b,c,d\}$ if $b=1$ and $\{a,b\},\{b,c\},\{c,d\},\{a,c\},\{b,d\}$ if $b=0$. Define the new label as $y'=(y,b')$, where $b'$ flips $b$ with probability $r$. This process yields a new sample $(hg',y')$. An illustration is given in Figure \ref{fig:positive-control}. 

\begin{figure}[!t]
\centering
\includegraphics[width=0.95\linewidth]{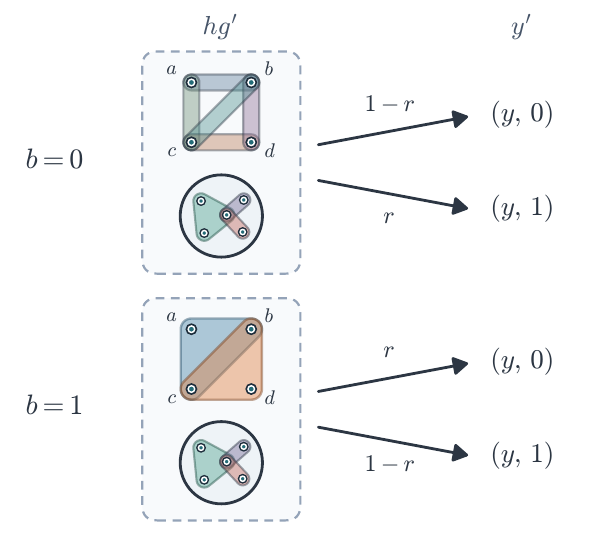}
\caption{Illustration of the positive control perturbation. For each sample $(hg,y)$, a disconnected component on vertices $\{a,b,c,d\}$ (top square) is added to the original hypergraph $hg$ (bottom circle) to form $hg'$: five $2$-hyperedges for $b=0$ and two $3$-hyperedges for $b=1$, which share the same clique expansion. The perturbed label $y'=(y,b')$ flips $b$ with probability $r$.}
\label{fig:positive-control}
\end{figure}

\begin{proposition}
\label{prop:positive-control}
Let $(HG,Y)$ denote a hypergraph dataset, and $(HG',Y')$ denote the hypergraph dataset obtained by perturbing all samples in $(HG,Y)$ as described above. Assume that the added vertices are identifiable in both representations. Then
\begin{align*}
\big[I(HG';Y')&-I(C(HG');Y')\big]\\
-\big[&I(HG;Y)-I(C(HG);Y)\big]=1-h(r),
\end{align*}
where
\[
h(r)=-r\log_2 r-(1-r)\log_2(1-r)
\]
is the binary entropy.
\end{proposition}
We defer the proof of this result to Appendix~\ref{appd-proof}.
Thus, this perturbation injects a small known mutual information into original $\Delta I$ and can characterize the detection threshold of our estimator. We test MINE estimator's sensitivity under this perturbation. As shown in Table \ref{tab:ablation-mi-injection}, though MINE has different sensitivity on different datasets, overall a small injected $\Delta I$ can be identified. Moreover, this method can be employed to determine the estimation threshold on new datasets. 
}
\begin{table}[!t]
\centering
\caption{Positive-control evaluation with known injected mutual information gaps. The sensitivity of the estimator varies across datasets and injection magnitudes.}
\label{tab:ablation-mi-injection}
\begin{tabular}{@{}cccc@{}}
\toprule
$1-h(r)$ & Twitter & Steam & IMDB \\
\midrule
0.02 & $0.000\pm0.001$ & $0.000\pm0.001$ & $0.023\pm0.007$ \\
0.05 & $0.006\pm0.004$ & $0.000\pm0.001$ & $0.009\pm0.012$ \\
0.10 & $0.016\pm0.010$ & $0.001\pm0.001$ & $0.016\pm0.009$ \\
0.20 & $0.043\pm0.018$ & $0.060\pm0.101$ & $0.011\pm0.012$ \\
0.50 & $0.160\pm0.025$ & $0.500\pm0.002$ & $0.269\pm0.040$ \\
\bottomrule
\end{tabular}
\end{table}

\subsubsection{Label Shuffling}

\begin{table*}[!t]
\centering
\caption{Result on randomly shuffled data. After label shuffling, all mutual information estimates remain near zero, indicating that the estimators do not detect spurious dependence.}
\label{tab:ablation-shuffel}
\begin{tabular}{lrrrr}
\toprule
Dataset & $I_{\mathrm{MINE}}(HG;Y)$ & $I_{\mathrm{MINE}}(G;Y)$ & $I_{\mathrm{G2PT}}(HG;Y)$ & $I_{\mathrm{G2PT}}(G;Y)$ \\
\midrule
RHG\_3 & $0.00\pm0.00$ & $0.00\pm0.00$ & $-0.06\pm0.10$ & $-0.04\pm0.04$ \\
RHG\_table & $0.00\pm0.00$ & $0.00\pm0.00$ & $0.33\pm0.60$ & $0.01\pm0.02$ \\
RHG\_pyramid & $0.00\pm0.00$ & $0.00\pm0.00$ & $-0.01\pm0.00$ & $0.01\pm0.02$ \\
IMDB & $0.00\pm0.00$ & $0.00\pm0.00$ & $-0.04\pm0.01$ & $-0.06\pm0.08$ \\
stream\_player & $0.00\pm0.00$ & $0.00\pm0.00$ & $0.03\pm0.01$ & $0.02\pm0.05$ \\
twitter\_friend & $0.00\pm0.00$ & $0.00\pm0.00$ & $-0.01\pm0.01$ & $-0.06\pm0.02$ \\
Hyperedge Counting & $0.00\pm0.00$ & $0.00\pm0.00$ & $-0.32\pm0.07$ & $0.02\pm0.02$ \\
\bottomrule
\end{tabular}
\end{table*}

We randomly shuffle the labels across samples, which removes any relationship between the (hyper)graph and the label, so the true mutual information with label is 0 for both the hypergraph and clique expanded graph. As shown in Table \ref{tab:ablation-shuffel}, the resulting estimates remain close to 0 across datasets and representations except $I_{\mathrm{G2PT}}(HG;Y)$ for Hyperedge Counting and RHG\_table, which we attribute to the unstable nature of transformer. Therefore, nonzero estimates obtained on the original datasets are not estimation artifacts.

\subsubsection{Data Size}

\begin{figure}[!t]
\centering
\includegraphics[width=1.0\linewidth]{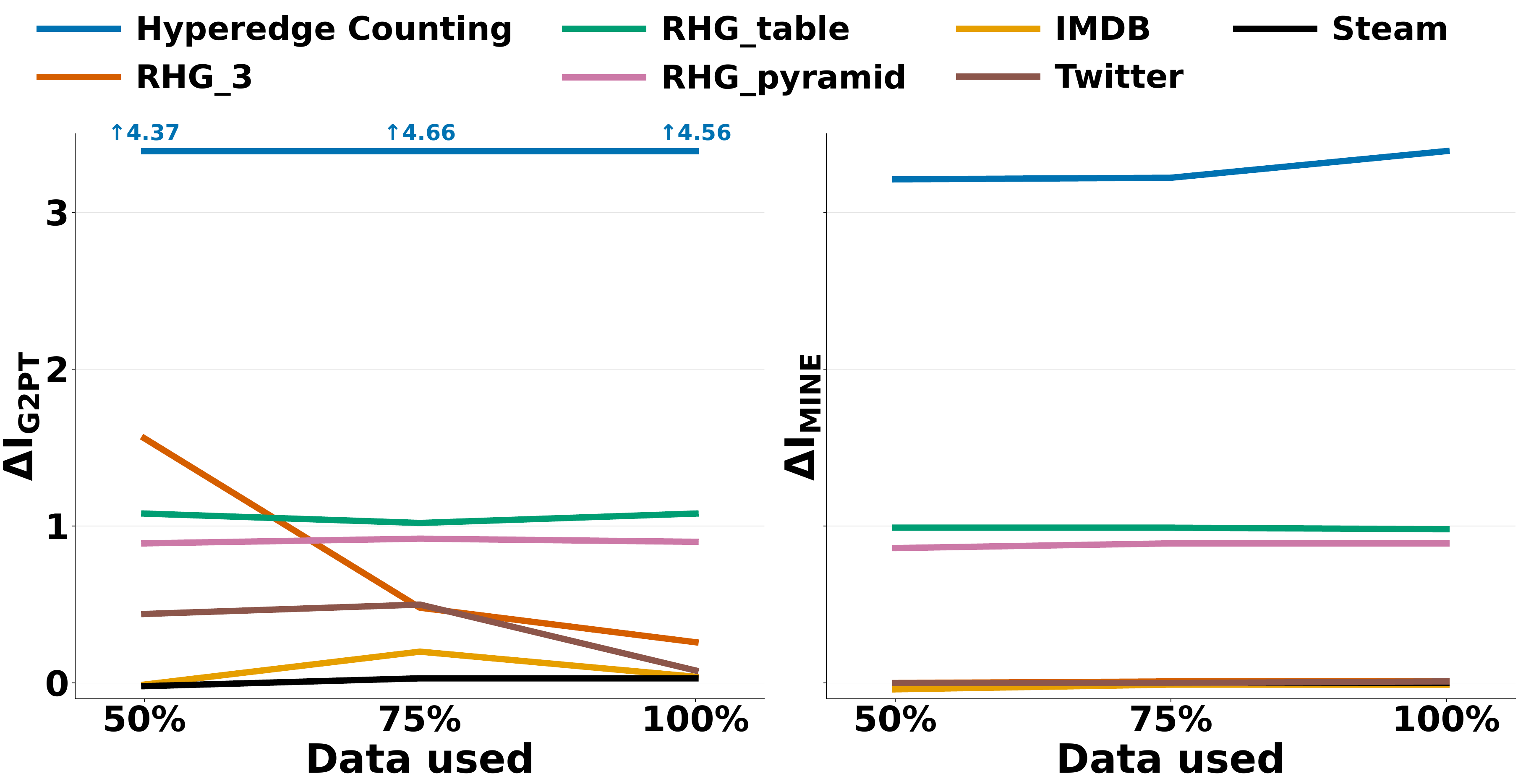}
\caption{Mutual information gap estimated under different sample size. The estimated mutual information gap remain broadly stable for different data size. Moreover, as data size scale up, $\Delta I_{\mathrm{G2PT}}$(RHG\_3) tendency to $0$, consistent with teh corresponding $0$ classification gap and that $\Delta I_{\mathrm{MINE}}=0$.}
\label{fig:ablation-data-size}
\end{figure}

We repeat mutual information estimations using \(50\%, 75\%\) of the available data. As shown in Figure \ref{fig:ablation-data-size}, the estimates remain broadly consistent. Moreover, as data size scale up, $\Delta I_{\mathrm{G2PT}}$ for RHG\_3 shows a tendency towards 0, consistent with RHG\_3's $\Delta I_{\mathrm{MINE}}=0$ and $0$ classification performance gap for RHG\_3.

\subsubsection{Hidden Dimension and Number of Layers}

\begin{figure}[!t]
\centering
\includegraphics[width=1.0\linewidth]{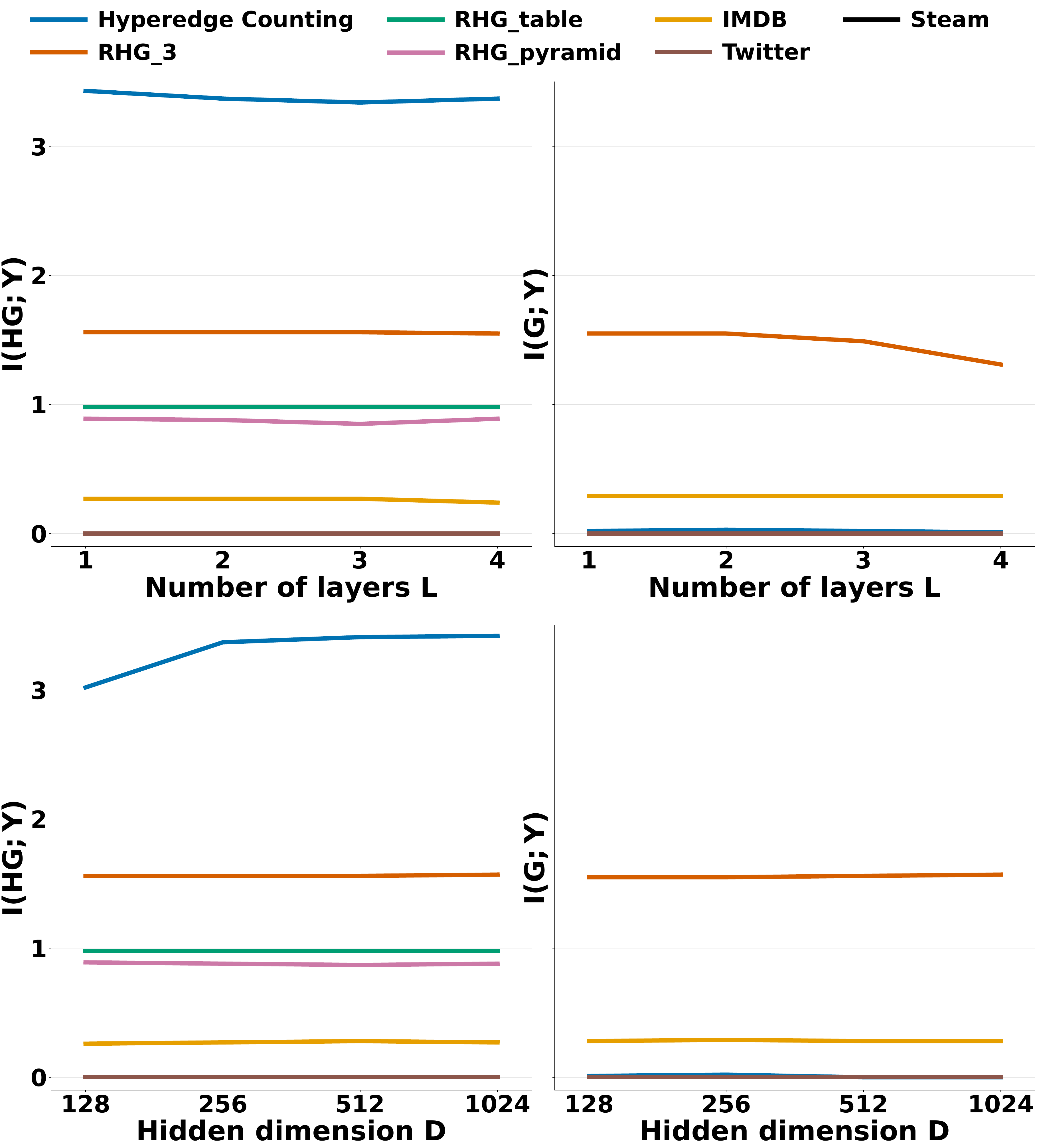}
\caption{MINE estimated mutual information with varying number of layers and hidden dimensions for (H)GNN encoder. Other hyperparameters are the same as in Table \ref{tab:delta-acc-vs-delta-mi}.}
\label{fig:ablation-layers-hidden-dim}
\end{figure}

As shown in Figure \ref{fig:ablation-layers-hidden-dim}, MINE estimated mutual information remain consistent under different HGNN layers and hidden dimensions. Therefore, our result reflects properties of datasets rather than of HGNN encoders. 

{
\subsubsection{Extension to Transductive Datasets}
We give an example of extending our framework beyond inductive hypergraph classification tasks. For a transductive node classification task, each node $v$ becomes a sample including: its k-hop ego-hypergraph, with all nodes within k hyperedge hops of $v$ and the original hyperedges fully inside this set; node features augmented by a one-hot hop distance to $v$; label $y$. This convert a transductive node classification task into a inductive hypergraph classification task. An example is  in Figure \ref{fig:ablation-transductive}. 
\begin{figure}[!t]
\centering
\includegraphics[width=0.8\linewidth]{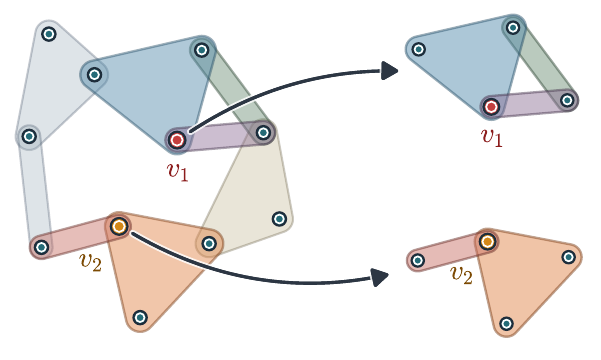}
\caption{Converting a transductive node classification task into a inductive hypergraph classification dataset. In this illustration, each converted hypergraph consist of a central node, all its 1 hop neighbor nodes and all hyperedges between these nodes. }
\label{fig:ablation-transductive}
\end{figure}

We use MINE estimator on Cora dataset and report the classification performance of original transductive dataset and converted inductive dataset in Table \ref{tab:ablation-transductive}.
\begin{table}[!t]
\centering
\caption{Comparison of transductive node classification and inductive hypergraph classification on Cora. Both settings exhibit comparable predictive performance. The small cross-entropy gaps are consistent with the near-zero estimated mutual information gap $\widehat{\Delta I}=0.02\pm0.07$.}
\label{tab:ablation-transductive}
\begin{tabular}{@{}lcc@{}}
\toprule
Metric & Transductive & Inductive \\
\midrule
$HG$ Acc. & $0.78\pm0.02$ & $0.79\pm0.01$ \\
$G$ Acc.  & $0.78\pm0.01$ & $0.78\pm0.02$ \\
\addlinespace[2pt]
$HG$ CE & $0.99\pm0.07$ & $1.04\pm0.04$ \\
$G$ CE  & $0.97\pm0.06$ & $1.05\pm0.06$ \\
\midrule
$\Delta\mathrm{CE}$ & $-0.02\pm0.03$ & $0.01\pm0.04$ \\
\bottomrule
\end{tabular}
\end{table}
The estimated mutual information gap is $\Delta I=0.02\pm0.07$. Thus, converting a transductive node clasification dataset into an inductive hypergraph classification dataset does not affect prediction performance and the near zero mutual information gap reflect the near zero performance gap. 
}
\section{Conclusion}

This work highlights that the presence of hypergraph structure alone does not make a dataset an effective benchmark for higher order learning. Datasets may fail to distinguish models that genuinely exploit higher order relations from those that rely only on pairwise structure when pairwise relation is sufficient for downstream tasks. We proposed the hypergraph-graph mutual information gap,
\(\Delta I = I(HG;Y)-I(G;Y)\), as a dataset level measure of whether the higher order information discarded by clique expansion is relevant to the prediction task, and consequently whether a dataset can evaluate a model's ability to learn such information.

Across the datasets studied, the estimated mutual information gaps were consistent with the classification results: large mutual information gaps were accompanied by substantial classification benefits from the hypergraph inputs, whereas negligible mutual information gaps corresponded to similar classification performance for hypergraph and graph inputs. Linear regression of cross entropy gap on mutual information gap yields slope near $1$ and interception near $0$, as predicted by Eq (\ref{eqn:thoery-delta-optimal-ce-delta-mi}). Moreover, when a representation enables near perfect classification, our estimators recovered mutual information value close to the theoretical value, namely the label entropy. These results support the mutual information gap as a principled diagnostic of task relevant higher order information.

Among the datasets considered in this work, higher order structure offers substantial label information on synthetic tasks (excluding RHG\_3), but provided only modest or no benefit on real world datasets (and RHG\_3). This suggests that real world tasks may not actually require information beyond pairwise relations, and that standard GNNs operating on appropriately constructed graphs may often be sufficient.

\section{Limitations and Future Directions}

We mainly considered featureless topological hypergraph datasets in inductive classification setting. Limited by computation resource, we have not tuned all possible hyperparameters at full range, which further deteriorate unstable neural estimators. Pairwise relation is restricted to clique expansion and future works could consider other types of expansion, \textit{e.g.} star expansion and graded expansion \cite{gailhard2026featureaware}. 

{
\appendices
\section{Details of G2PT Sequence Construction}
\label{appd-g2pt-method}

The Graph Generative Pre-trained Transformer (G2PT, \cite{g2ptpaper}) provides a framework for generating graphs from their sequential representations. We generalize this method to hypergraph generation. Specifically, each hypergraph is first transformed into a bipartite graph through star expansion, after which the generation process of G2PT is adapted to accommodate the bipartite structure. The probability of each hypergraph is then calculated from the probabilities of its corresponding sequences.

\paragraph{Star Expansion}
Consider a hypergraph \(HG=(V,E)\), with \(|V|=n\) and \(|E|=m\). Through star expansion, the original vertices are represented as nodes of type $A$, denoted by $v_1,\ldots,v_n$, while the hyperedges are represented as nodes of type $B$, denoted by $v_{n+1},\ldots,v_{n+m}$. An edge between $v_i$ and $v_j$, where $i\in\{1,\ldots,n\}$ and $j\in\{n+1,\ldots,n+m\}$, exists if and only if the original vertex corresponding to $v_i$ belongs to the hyperedge represented by $v_j$. The resulting bipartite graph therefore preserves the incidence structure of the original hypergraph.

\paragraph{Sequence of Each Bipartite Graph}
Each bipartite graph is represented by a sequence of the following form:
\begin{align}
\label{g2ptseq}
&[SOG],L,[EOL],I_1,\ldots,I_n,[EON],\nonumber\\
&I_{n+1},\ldots,I_{n+m},[EOE],\nonumber\\
&\{I_{i_1},I_{j_1}\},\ldots,\{I_{i_k},I_{j_k}\},[EOG].
\end{align}
Here, $[SOG]$ and $[EOG]$ denote the start and end of the graph sequence, respectively, while $L$ denotes the sample label. The tokens $[EOL]$, $[EON]$, and $[EOE]$ mark the end of the label, original vertex, and hyperedge segments, respectively. The tokens $I_1,\ldots,I_n$ represent the original vertices, whereas $I_{n+1},\ldots,I_{n+m}$ represent the auxiliary nodes associated with the hyperedges. Each pair $\{I_i,I_j\}$, with $i\in\{1,\ldots,n\}$ and $j\in\{n+1,\ldots,n+m\}$, encodes an incidence relation between an original vertex and a hyperedge.

The overall sequence length is therefore
\[
6+n+m+2\sum_{i=1}^{m}|e_i|,
\]
where $e_i$ denotes the $i$th hyperedge of the original hypergraph.

To obtain a sequence as in Eq.~(\ref{g2ptseq}), we generalize the node ordering procedure in Algorithm~1 of \cite{g2ptpaper}. The original vertices $v_1,\ldots,v_n$ are first randomly ordered. To determine the ordering of hyperedges, we select a vertex with minimum degree, where the degree corresponds to the number of hyperedges containing that vertex. If the selected vertex belongs to a single candidate hyperedge, that hyperedge is chosen. Otherwise, additional minimum-degree vertices shared by the candidate hyperedges are selected to progressively restrict the candidate set until a unique hyperedge is identified. Whenever two vertices have the same degree, the vertex with the smaller index is selected. This procedure is repeated to obtain an ordering of all hyperedges, thereby determining their correspondence to the auxiliary nodes $v_{n+1},\ldots,v_{n+m}$.

For instance, consider the following incidence segment of a sequence:
\begin{align*}
\ldots,&[EOE],v_3,v_{n+1},v_5,v_{n+1},\\
&v_2,v_{n+2},v_1,v_{n+2},v_8,v_{n+2},\ldots
\end{align*}
The hyperedge corresponding to $v_{n+1}$ contains vertices $v_3$ and $v_5$, with $\deg(v_3)<\deg(v_5)$. Similarly, the hyperedge corresponding to $v_{n+2}$ contains vertices $v_2$, $v_1$, and $v_8$, with $\deg(v_2)<\deg(v_1)<\deg(v_8)$.

Given a sequence prefix $y$, we denote the set of admissible next tokens by $A(y)$. For example, only $[EOL]$ can follow the label token. Consequently, $A([SOG]L)=\{[EOL]\}$, $p([EOL]\mid[SOG]L)=1$, and $p(x\mid[SOG]L)=0$ for all $x\neq[EOL]$.

\paragraph{Calculating Probability}
When estimating mutual information, the probability of the next token $b\in A(y)$ is normalized according to the grammar constraint:
\begin{align}
\label{eqn-grammar-prob}
p(b\mid y)=\frac{z(b\mid y)}{\sum_{a\in A(y)}z(a\mid y)},
\end{align}
where $y$ denotes the sequence prefix and $z(a\mid y)$ and $z(b\mid y)$ denote the token probabilities produced by the model before grammar-constrained normalization.

By sampling $k$ possible vertex orderings and their corresponding sequences, the probability of a hypergraph is approximated as
\begin{align}
\label{eqn:prob-of-hypergraph}
p(HG\mid y)=\frac{|S(HG)|}{k}\sum_{i=1}^{k}p(s_i\mid y),
\end{align}
where $S(HG)$ denotes the set of all possible structural sequences corresponding to $HG$. The number of possible sequences depends on the hypergraph structure and is independent of its label.

The mutual information is estimated as
\[
\widehat{I}(X;Y)=\frac{1}{N}\sum_{i=1}^{N}\log_2
\frac{p(x_i\mid y_i)}{\sum_{c\in\mathcal{Y}}p(c)p(x_i\mid c)}.
\]
Therefore, the combinatorial factor in Eq.~(\ref{eqn:prob-of-hypergraph}) cancels in the likelihood ratio, and its explicit calculation is not required.

\section{Proof of propositions}
\label{appd-proof}

\begin{restatedproposition}{prop-synthetic-data}
Under the above construction, for any fixed $N$, all generated hypergraphs have the same clique expanded graph. The mutual information values are
\[
I(HG;Y)=4.4229\ \text{bits}\qquad I(G;Y)=0.0792\ \text{bits}.
\]
\end{restatedproposition}

\begin{proof}
Any two vertices either belong to different groups, in which case there exists a selected group subset $S$ whose induced hyperedge $e_S$ contains both groups, or belong to the same group, in which case they co-occur in any hyperedge containing that group. Therefore, the clique-expanded graph is always the complete graph $K_N$.

Since the label is the number of hyperedges, it is deterministic given the original hypergraph $HG$. Hence
\[
H(Y\mid HG)=0,
\qquad
I(HG;Y)=H(Y).
\]
On the other hand, the clique-expanded graph is always $K_N$, so it contains no information beyond $N$. Therefore,
\[
I(G;Y)=I(N;Y).
\]

For each $N$, the number of samples with label $b$ is
\[
c(b,N)=\sum_{a=2}^N\sum_{r=2}^a p_a(N)\mathbf{1}\left[\binom{a}{r}=b\right],
\]
where $p_a(N)$ is the number of ways to partition $N$ into $a$ positive integers, disregarding their order. For example, $p_2(5)=2$, with partitions $5=1+4=2+3$. Therefore, it is possible for two samples to be the same. For example, with $N=5,a=2$, the only possible value for $r$ is $2$, and both partitions above produce one hyperedge connecting all $5$ nodes. Repeated samples are counted according to their multiplicity. Define the total number of samples with label $b$, $c(b)$, the total number of samples with $N$ nodes, $c(N)$, and the total number of samples $c$ as
\[
c(b)=\sum_{N=4}^{15}c(b,N),\quad
c(N)=\sum_b c(b,N),\quad
c=\sum_b c(b).
\]
The summation over $b$ is taken over all possible numbers of hyperedges. The corresponding probabilities are
\[
\begin{aligned}
&p(b)=\frac{c(b)}{c},\quad p(N)=\frac{c(N)}{c},\\
&p(b,N)=\frac{c(b,N)}{c},\quad p(b\mid N)=\frac{p(b,N)}{p(N)}.
\end{aligned}
\]
Then we have
\[
\begin{aligned}
H(Y)&=-\sum_b p(b)\log_2 p(b),\\
H(Y\mid N)&=-\sum_{N=4}^{15}p(N)\sum_b p(b\mid N)\log_2 p(b\mid N),
\end{aligned}
\]
where terms with zero probability are taken to be zero. Substituting the above probabilities into these expressions and using $I(HG;Y)=H(Y)$ and $I(G;Y)=H(Y)-H(Y\mid N)$ yields
\[
I(HG;Y)=4.4229\ \text{bits}\qquad I(G;Y)=0.0792\ \text{bits}.
\]
\end{proof}

\begin{restatedproposition}{prop:positive-control}
Let $(HG,Y)$ denote a hypergraph dataset, and $(HG',Y')$ denote the hypergraph dataset obtained by perturbing all samples in $(HG,Y)$ as described above. Assume that the added vertices are identifiable in both representations. Then
\begin{align*}
\big[I(HG';Y')&-I(C(HG');Y')\big]\\
-\big[&I(HG;Y)-I(C(HG);Y)\big]=1-h(r),
\end{align*}
where
\[
h(r)=-r\log_2 r-(1-r)\log_2(1-r)
\]
is the binary entropy.
\end{restatedproposition}

\begin{proof}
Let $\Delta$ denote the added disconnected hypergraph with four vertices. Since the added vertices are identifiable, $HG'$ uniquely determines $(HG,\Delta)$. Then we have
\begin{align*}
I(HG';Y')=&I(HG,\Delta;Y,B')\\
=&I(\Delta;B')+I(HG;B'\mid\Delta)\\
+&I(HG;Y\mid B')\\
+&I(\Delta;Y\mid B',HG).
\end{align*}
Since the added hypergraph $\Delta$ and the perturbed bit $B'$ are jointly independent of the original sample $(HG,Y)$,
\begin{align*}
I(HG;B'\mid\Delta)&=I(\Delta;Y\mid B',HG)=0,\\
I(HG;Y\mid B')&=I(HG;Y).
\end{align*}
Since $\Delta$ uniquely determines $B$, and $B'$ is obtained by independently flipping $B$ with probability $r$, we have
\[
I(\Delta;B')=I(B;B')=1-h(r).
\]
Therefore,
\begin{align*}
I(HG';Y')&=I(\Delta;B')+I(HG;Y)\\
&=I(HG;Y)+1-h(r).
\end{align*}
Since the clique expansion of the added hypergraph $C(\Delta)$ is always the same graph, $I(C(\Delta);B')=0$. Moreover, $C(HG')$ uniquely determines $C(HG)$ and differs from it only by the fixed added component. By independence of $B'$ from the original sample, we have
\[
I(C(HG');Y')=I(C(HG);Y).
\]
Combining the above equalities yields
\begin{align*}
\big[I(HG';Y')&-I(C(HG');Y')\big]\\
-\big[&I(HG;Y)-I(C(HG);Y)\big]=1-h(r).
\end{align*}
\end{proof}

}

\bibliographystyle{IEEEtran}
\bibliography{tkde2027}

\end{document}